\documentclass[letterpaper]{article} 
\usepackage[preprint]{aaai2027}
\usepackage[hyphens]{url}  
\usepackage{graphicx} 
\usepackage{natbib}  
\usepackage{caption} 
\usepackage{booktabs}
\usepackage{multirow}
\usepackage{xcolor}
\usepackage{colortbl}
\usepackage{graphicx}
\newcommand{\poschg}[1]{\textcolor{green!60!black}{#1}}
\newcommand{\negchg}[1]{\textcolor{red}{#1}}
\newcommand{\baseval}[1]{\textcolor{gray}{#1}}
\usepackage{algorithm}
\usepackage{subcaption}
\usepackage{amsmath,amssymb,bm,algpseudocode}
\usepackage{xcolor}
\usepackage{tikz}

\definecolor{RipplePurple}{HTML}{7936C6}
\definecolor{RippleLavender}{HTML}{D9C3F2}
\definecolor{RippleCyan}{HTML}{93E0E8}

\DeclareRobustCommand{\stableanchor}{%
  \raisebox{-0.18ex}{%
    \tikz[x=1ex,y=1ex]{%
      \path[use as bounding box]
        (0,0) rectangle (1.55,1.55);

      \path[
        draw=RipplePurple,
        fill=RippleLavender,
        line width=0.7pt,
        line join=round
      ]
        (0.775,1.48) --
        (1.48,0.775) --
        (0.775,0.07) --
        (0.07,0.775) --
        cycle;
    }%
  }%
}

\usepackage{newfloat}
\usepackage{listings}
\DeclareCaptionStyle{ruled}{labelfont=normalfont,labelsep=colon,strut=off} 
\floatstyle{ruled}
\newfloat{listing}{tb}{lst}{}
\floatname{listing}{Listing}

\usepackage{booktabs}

\usepackage{xcolor}

\title{RIPPLE: Exploiting Token Stability Propagation for Efficient Diffusion LLM Decoding}
\author{
    Xinchen Ma\textsuperscript{\rm 1},
    Ling Wang,
    Xiaoman Wang\textsuperscript{\rm 1},
    Yunshi Lan\textsuperscript{\rm 1}\corresponding
}
\affiliations{
    \textsuperscript{\rm 1}East China Normal University\\
    xinchen.ma@stu.ecnu.edu.cn, lingwang@alumni.tongji.edu.cn\\
    xmwang@stu.ecnu.edu.cn, yslan@dase.ecnu.edu.cn
}

\begin{document}

\maketitle

\begin{abstract}

Masked diffusion large language models (dLLMs) promise fast generation through parallel token unmasking, yet their practical decoding efficiency is often limited by conservative block-wise decoding.
Existing block-wise diffusion decoders restrict token commitment to the current active block, typically selecting only a subset of high-confidence tokens. As a result, already-stabilized tokens outside the active block are not committed until the frontier reaches them, leaving much of the model's potential parallelism unrealized.
We observe an empirical regularity in the denoising process: \textit{once a token's predictive distribution stops changing across denoising steps, its neighbors tend to stabilize shortly afterward, propagating outward like a ripple.}
Based on this observation, we introduce \textbf{RIPPLE}, a training-free decoding algorithm with a stability-aware scheduling strategy. Within the current active block, RIPPLE commits multiple high-confidence tokens in parallel. Once a token stabilizes, RIPPLE expands decoding to neighboring positions around it, including those outside the current block. This allows decoding to follow stability propagation rather than rigid block boundaries.
Across five common benchmarks, RIPPLE achieves up to a 5.1$\times$ step-level speedup while matching or improving task accuracy, yielding a better accuracy--efficiency trade-off than existing decoding methods.


\end{abstract}


\section{Introduction}
\label{sec:intro}


\begin{figure}[t]
\centering
\includegraphics[width=\columnwidth]{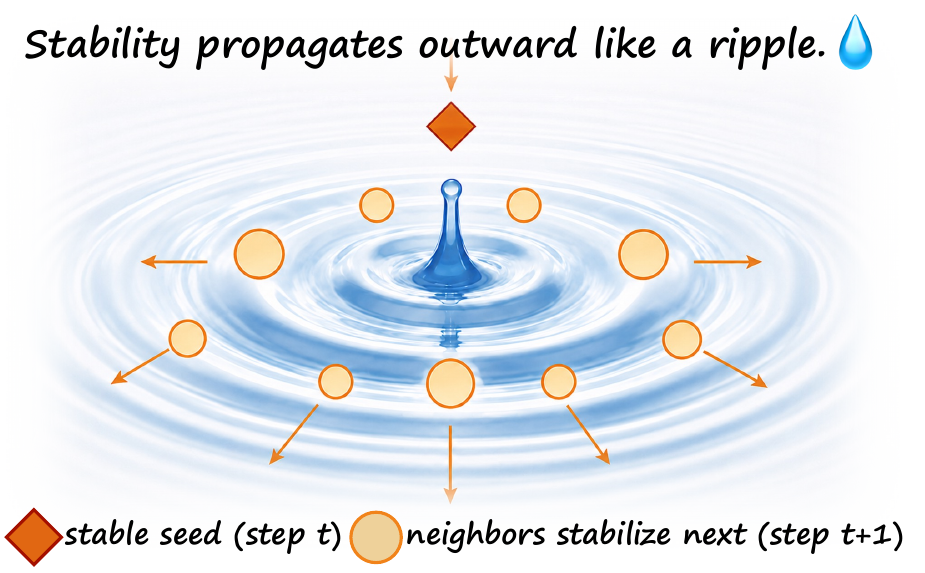}
\caption{
\textsc{RIPPLE} turns stable out-of-window tokens into seeds for local window expansion, shifting masked diffusion decoding from position-driven scheduling to stability-driven parallel decoding.
}
\label{fig:teaser}
\end{figure}

Autoregressive large language models generate text sequentially from left to right~\cite{leviathan2023fast}. Because each new token can be produced only after all preceding tokens have been generated, decoding requires one step per token, causing inference latency to increase approximately linearly with output length. Meanwhile, diffusion models have achieved remarkable success in continuous generation domains such as image and video synthesis~\cite{ho2020denoising,ho2022video}, where iterative denoising naturally supports parallel refinement. Motivated by this success, recent studies have extended diffusion-based generation to discrete text. Among the resulting formulations, Masked diffusion large language models (dLLMs) have emerged as a prominent paradigm: during the forward process, tokens are progressively replaced by an absorbing \texttt{[MASK]} state, while the reverse process iteratively reconstructs the sequence from partially or fully masked inputs. Recent diffusion large language models, including LLaDA~\cite{nie2025largelanguagediffusionmodels} and Dream~\cite{ye2025dream}, scale this paradigm to large-scale language modeling and achieve performance competitive with similarly sized autoregressive models. Unlike autoregressive models, dLLMs predict distributions for all masked positions simultaneously and are not restricted to a fixed left-to-right generation order. They can flexibly resolve tokens at arbitrary positions and commit multiple tokens within a single denoising step. This any-order, token-level parallelism offers the potential to substantially reduce the number of model decoding steps, thereby breaking the strict sequential bottleneck of autoregressive decoding.

In practice, however, the parallel potential of masked diffusion language models remains difficult to realize. Aggressively unmasking many positions at once can degrade generation quality, because jointly committed tokens are decoded under weak conditional dependence~\cite{wu2025fast,liang2026cd4lm}. As a result, existing diffusion decoders often adopt conservative block-wise schedules: they restrict commitment to a frontier-based active region and commit only a subset of high-confidence tokens inside that region. While this improves reliability, it also introduces a scheduling bottleneck. Each forward pass computes predictions for all masked positions, yet the decoder only acts on positions selected by the current position-driven schedule. Tokens that have already become stable outside the active region must wait until the frontier reaches them, wasting decoding steps and leaving much of the model's parallel prediction capacity unused~\cite{luo2026dsb,zou2026breaking,chen2026stdec,wang2025timefeatureexploitingtemporal,li2025diffusion}.

This paper starts from a simple question: \textit{\textbf{can the decoder exploit stable future tokens before the block frontier reaches them?}} We find that many out-of-window tokens become stable far before they are eligible for commitment. For example, the answer option in a multiple-choice problem or the final numeric answer in a mathematical reasoning problem may settle earlier than the reasoning steps, even when it lies far to the right of the current active region. More importantly, such stabilization is not an isolated event. As illustrated in Figure~\ref{fig:teaser}, once a token stabilizes, its neighboring tokens often stabilize in subsequent denoising steps, forming a ripple-like local propagation pattern along the sequence. This suggests that token stability can serve as a useful scheduling signal beyond frontier-based position schedules.

Motivated by this observation, we propose \textsc{RIPPLE}, a training-free decoding algorithm that follows the local propagation of token stability. Different from the existing decoding schedule, RIPPLE innovatively combines two complementary mechanisms. Inside the active region, it preserves confidence-based batch commitment to exploit safe parallel decoding. Outside the active region, it detects stable high-confidence seed tokens and uses them to trigger ripple expansion, proactively scheduling their neighboring stable tokens into subsequent decoding steps. In this way, the decoding order no longer follows only a monotonic positional frontier, but can also expand around emerging stable structures. RIPPLE therefore changes decoding from a purely position-driven schedule to a stability-driven one.

RIPPLE requires no retraining, no auxiliary draft model, and no architectural modification. It is a drop-in decoding strategy for masked diffusion language models. On LLaDA-8B-Instruct and LLaDA-1.5, across MBPP, HumanEval, ASDiv, MMLU-Pro, and TruthfulQA, RIPPLE achieves a better accuracy--efficiency trade-off than existing baselines, substantially reducing the number of decoding steps while maintaining or improving task accuracy.

Our contributions are summarized as follows:
\begin{itemize}
  \item We identify and quantify a ripple-like local propagation pattern in masked diffusion language model decoding: once a token stabilizes, its neighboring tokens are more likely to stabilize in subsequent denoising steps.
  \item We propose \textsc{RIPPLE}, a training-free decoding algorithm that combines confidence-based batch commitment within the active region with out-of-region ripple expansion around stable seed tokens.
  \item We show that RIPPLE improves the accuracy--efficiency Pareto frontier across multiple benchmarks and model variants, reducing decoding steps while preserving or improving generation accuracy.
\end{itemize}

\section{Related Work}
\label{sec:related}

Existing efforts to accelerate dLLM inference mainly follow two complementary directions: reducing the number of denoising steps through parallel token commitment and improving computational efficiency through caching and adaptive decoding schedules.

\paragraph{Parallel Token Commitment.}
A major line of work accelerates dLLM by reducing the number of denoising steps through parallel token commitment. Early samplers commit a fixed number of high-confidence tokens at each step~\citep{sahoo2024simple,nie2025largelanguagediffusionmodels}. Fast-dLLM and the multimodal diffusion model Dimple instead adapt the number of committed tokens according to prediction confidence~\citep{wu2025fast,yu2025dimple}. To mitigate errors introduced by aggressive parallel decoding, Saber and WINO allow unreliable commitments to be re-masked and revised~\citep{dong2026saber,hong2025wide}. DEMASK estimates pairwise dependencies between masked positions and selects low-dependency token sets for parallel unmasking~\citep{ringel2026dependency}. These methods improve the quality--efficiency trade-off by controlling the degree of parallelism, but their decisions are still primarily based on token-wise confidence.

\paragraph{Caching and Adaptive Decoding Schedules.}
Another line of work improves inference efficiency by reducing redundant computation through representation reuse and refining token selection through adaptive decoding schedules. Block Diffusion enables KV-cache reuse across completed blocks~\citep{arriola2025block}, while Fast-dLLM additionally introduces an approximate block-wise KV cache for pretrained bidirectional dLLMs~\citep{wu2025fast}. dKV-Cache, dLLM-Cache, and FlashDLM further reuse intermediate representations according to their temporal stability or feature similarity~\citep{ma2026dkv,liu2025dllm,hu2025flashdlmacceleratingdiffusionlanguage}. Meanwhile, adaptive schedulers improve token selection by dynamically adjusting block boundaries, active regions, or commitment thresholds using confidence and stability signals~\citep{lu2025adablock,luo2026dsb,xia2026depcap,zou2026breaking,chen2026stdec,wu2026stabilityweighteddecodingdiffusionlanguage}. 

Prior methods use future stability primarily to determine whether an individual token can be committed. RIPPLE instead treats a stable future token as a scheduling event: the seed constructs a temporary neighborhood candidate set that is evaluated in the next denoising step, enabling the decoding frontier to emerge at multiple non-contiguous regions.



\begin{figure*}[t]
\centering
\includegraphics[width=\textwidth]{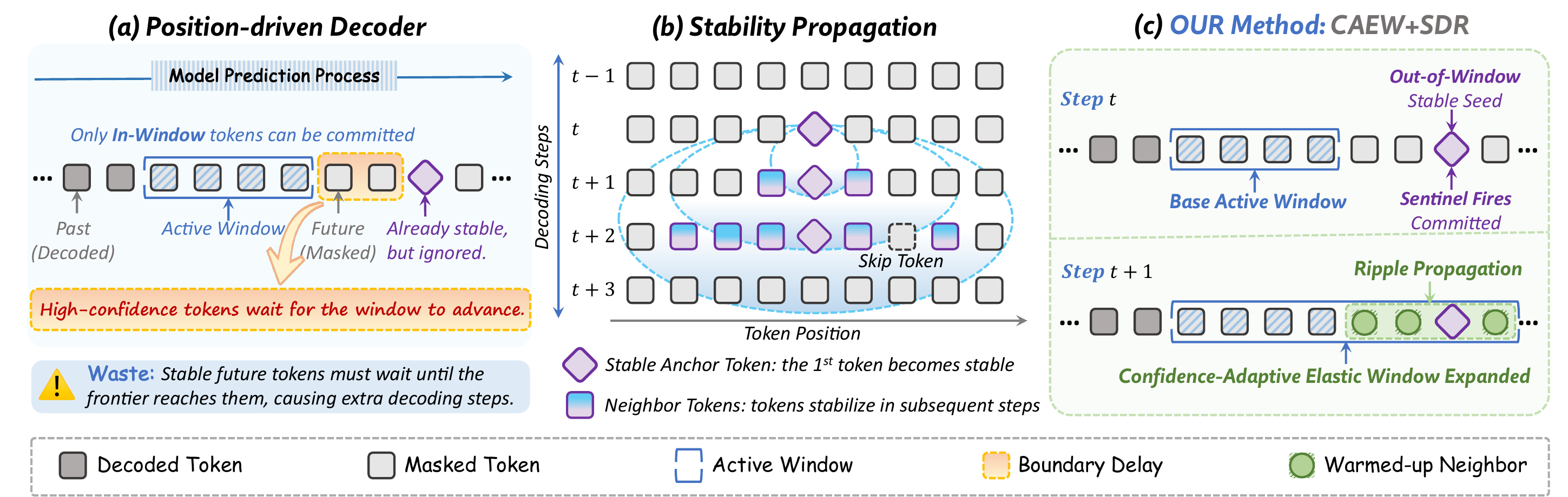}
\caption{
\textbf{Illustration of stability-driven decoding in \textsc{RIPPLE}.}
\textbf{(a)} Position-driven decoding commits only within the active window, forcing already-stable future tokens to wait until the frontier reaches them.
\textbf{(b)} Stability propagates spatially: once a token stabilizes (\stableanchor), its neighbors tend to follow in later steps, spreading outward like a ripple.
\textbf{(c)} \textsc{RIPPLE} pairs two components: inside the window, \emph{Confidence-Adaptive Elastic Window} (CAEW) commits multiple confident tokens per step; beyond it, \emph{Stability-Driven Ripple} (SDR) commits out-of-window stable \emph{seeds} and expands the next window toward their neighbors.
}
\label{fig:overview}
\end{figure*}

\section{Preliminaries}

In this section, we briefly review the inference process of diffusion large language models and the widely adopted semi-autoregressive (Semi-AR) decoding paradigm.

\paragraph{Inference Process of dLLMs.}
Diffusion large language models generate text by iteratively denoising an initially fully masked sequence.
Given a target sequence length $L$, decoding starts from
\begin{equation*}
x_T = ([\texttt{MASK}], \ldots, [\texttt{MASK}]) \in V^{L},
\end{equation*}
where $V$ denotes the vocabulary.
The model then performs $T$ denoising steps, where $T$ is a tunable sampling hyperparameter, to reconstruct the initial clean text $x_0$.

Let
\begin{equation*}
M_t = \{j \mid x_t^j = \texttt{[MASK]}\}
\end{equation*}
denote the set of masked positions at step $t$.
Its size is determined by a predefined masking schedule:
\begin{equation*}
|M_t| \approx \alpha_t L,
\end{equation*}
where $\alpha_T=1$, $\alpha_0=0$, and the masking ratio decreases as decoding proceeds from $t=T$ to $t=0$.
At step $t$, the model predicts a token based on the distribution $p_j^t(\cdot)$ across vocabulary $V$ for every masked position $j\in M_t$.
The confidence score of position $j$ is defined as
\begin{equation*}
s_j^t = \max_{v\in V} p_j^t(v).
\end{equation*}
To obtain $x_{t-1}$, the other low-confidence positions remain masked, forming a new masked set $M_{t-1}$ with
\begin{equation*}
|M_{t-1}| \approx \alpha_{t-1}L.
\end{equation*}
The positions in $M_t\setminus M_{t-1}$ are committed using their predicted tokens.
This process is repeated until no masked positions remain, yielding the final sequence $x_0$.

\paragraph{Semi-Autoregressive Decoding.}
To improve generation quality and controllability, many diffusion language models adopt semi-autoregressive decoding.
The output sequence is partitioned into contiguous blocks, which are activated sequentially from left to right, while diffusion decoding is performed in parallel within an active block $\mathcal{B}$. 
Although Semi-AR decoding constrains the generation order, it often provides a more favorable quality--efficiency trade-off than fully parallel any-order decoding.

\subsection{Key Limitation of Semi-Autoregressive Decoding}\label{sec:KeyLimitation}

Semi-autoregressive decoding supports parallel generation within each active block while enforcing sequential progression across blocks.
Although effective in practice, this block-level schedule restricts the extent to which dLLMs can exploit predictions outside the current active region.

To better understand this limitation, we systematically analyze Semi-AR decoding and obtain the following observations.
\paragraph{Observation 1: Block-Boundary Delay.}
We call the prediction at a masked position \emph{stable} if it remains
unchanged across consecutive denoising steps, even though the position is still masked and has not yet been committed. We observe that many positions in future blocks become stable well before their corresponding blocks are activated. We refer to such positions as \emph{cross-block stable seed tokens}.


Because Semi-AR decoding strictly follows block boundaries, these stable predictions cannot be committed until the decoding frontier reaches their blocks.
This delay introduces unnecessary decoding iterations and wastes forward passes that could otherwise be used to exploit already reliable predictions.

\paragraph{Observation 2: Local Propagation of Token Stability.}
Stable tokens tend to appear in local clusters rather than being uniformly distributed across the sequence.
Quantitatively, under vanilla LLaDA decoding on HumanEval, $95.7\%$ of committed tokens have at least one previously decoded token within a radius of $2$, confirming that decoding is strongly spatially clustered rather than uniformly scattered.
More importantly, this clustering is also temporally directed: once a token is committed, $79.9\%$ of its still-masked neighbors within a radius of $2$ are decoded within the next two steps.
This produces a spatio-temporal pattern in which stabilization progressively expands around an early-stabilized token.
This observation does not by itself imply a causal relationship between neighboring tokens.
Instead, it suggests that local stability patterns provide useful scheduling signals that are not captured by rigid block-wise progression.


Together, these observations show that strict block boundaries prevent many already stable predictions from being committed as early as possible, creating a substantial gap between the potential parallelism of diffusion language models and their practical decoding efficiency.

\begin{table*}[t]
\centering
\small
\setlength{\tabcolsep}{4.2pt}
\renewcommand{\arraystretch}{1.12}
\resizebox{\textwidth}{!}{
\begin{tabular}{llccccccc}
\toprule
\textbf{Task} & \textbf{Metric} & \textbf{Vanilla} & \textbf{PC-sampler} & \textbf{Fast-dLLM} & \textbf{KLASS} & \textbf{Saber} & \textbf{AHD} & \cellcolor{blue!5}\textbf{Ours} \\
\midrule

\multirow{2}{*}{\textbf{HumanEval}}
& \textit{Score} $\uparrow$
& \baseval{40.85}
& 40.24 \negchg{(-0.61)}
& 41.46 \poschg{(+0.61)}
& 40.85 \negchg{(0.00)}
& 36.59 \negchg{(-4.26)}
& \textbf{43.29} \poschg{(+2.44)}
& \cellcolor{blue!5} 42.68 \poschg{(+1.83)}\\
& \textit{Step} $\downarrow$
& \baseval{256}
& 256
& 78.36 \poschg{(-69\%)}
& 131.48 \poschg{(-49\%)}
& 82.83 \poschg{(-68\%)}
& 77.24 \poschg{(-70\%)}
& \cellcolor{blue!5} \textbf{72.77} \poschg{(-72\%)} \\
\midrule

\multirow{2}{*}{\textbf{MBPP}}
& \textit{Score} $\uparrow$
& \baseval{29.20}
& 31.20 \poschg{(+2.00)}
& 29.40 \poschg{(+0.20)}
& 29.20 \negchg{(0.00)}
& 26.00 \negchg{(-3.20)}
& 31.20 \poschg{(+2.00)}
& \cellcolor{blue!5} \textbf{34.60} \poschg{(+5.40)} \\
& \textit{Step} $\downarrow$
& \baseval{256}
& 256
& 70.05 \poschg{(-73\%)}
& 113.26 \poschg{(-56\%)}
& 71.79 \poschg{(-72\%)}
& 66.03 \poschg{(-74\%)}
& \cellcolor{blue!5} \textbf{62.55} \poschg{(-76\%)} \\
\midrule

\multirow{2}{*}{\textbf{MMLU-Pro}}
& \textit{Score} $\uparrow$
& \baseval{35.57}
& 33.90 \negchg{(-1.67)}
& 35.70 \poschg{(+0.13)}
& 35.67 \poschg{(+0.10)}
& 36.10 \poschg{(+0.53)}
& 37.42 \poschg{(+1.85)}
& \cellcolor{blue!5} \textbf{38.01} \poschg{(+2.44)}\\
& \textit{Step} $\downarrow$
& \baseval{256}
& 256
& 134.76 \poschg{(-47\%)}
& 187.17 \poschg{(-27\%)}
& \textbf{123.83} \poschg{(-52\%)}
& 133.06 \poschg{(-48\%)}
& \cellcolor{blue!5} 128.69 \poschg{(-50\%)}\\
\midrule

\multirow{2}{*}{\textbf{TruthfulQA}}
& \textit{Score} $\uparrow$
& \baseval{40.39}
& 40.39 \negchg{(0.00)}
& 40.39 \negchg{(0.00)}
& 40.39 \negchg{(0.00)}
& 40.76 \poschg{(+0.37)}
& 41.49 \poschg{(+1.10)}
& \cellcolor{blue!5} \textbf{42.84}\poschg{(+2.45)} \\
& \textit{Step} $\downarrow$
& \baseval{256}
& 256
& 67.22 \poschg{(-74\%)}
& 85.56 \poschg{(-67\%)}
& 53.25 \poschg{(-79\%)}
& 52.91 \poschg{(-79\%)}
& \cellcolor{blue!5} \textbf{50.39} \poschg{(-80\%)}\\
\midrule

\multirow{2}{*}{\textbf{ASDiv}}
& \textit{Score} $\uparrow$
& \baseval{75.57}
& 74.19 \negchg{(-1.38)}
& 74.79 \negchg{(-0.78)}
& 75.40 \negchg{(-0.17)}
& 75.18 \negchg{(-0.39)}
& 77.09 \poschg{(+1.52)}
& \cellcolor{blue!5} \textbf{79.91} \poschg{(+4.34)} \\
& \textit{Step} $\downarrow$
& \baseval{256}
& 256
& 65.57 \poschg{(-74\%)}
& 115.35 \poschg{(-55\%)}
& 73.37 \poschg{(-71\%)}
& 61.58 \poschg{(-76\%)}
& \cellcolor{blue!5} \textbf{57.63} \poschg{(-77\%)}\\
\midrule

\multirow{2}{*}{\textbf{Average}}
& \textit{Score} $\uparrow$
& \baseval{44.32}
& 43.98 \negchg{(-0.33)}
& 44.35 \poschg{(+0.03)}
& 44.30 \negchg{(-0.01)}
& 42.93 \negchg{(-1.39)}
& 46.10 \poschg{(+1.78)}
& \cellcolor{blue!5} \textbf{47.61} \poschg{(+3.29)} \\
& \textit{Step} $\downarrow$
& \baseval{256}
& 256
& 83.19 \poschg{(-68\%)}
& 126.56 \poschg{(-51\%)}
& 81.01 \poschg{(-68\%)}
& 78.16 \poschg{(-69\%)}
& \cellcolor{blue!5} \textbf{74.41} \poschg{(-71\%)} \\

\bottomrule
\end{tabular}
}
\caption{Evaluation results on LLaDA-8B-Instruct across five benchmarks. Parentheses show the change relative to vanilla decoding; the best score and fewest steps are in bold.
}
\label{tab:main_results_llada8b}
\end{table*}

\section{Method}
\label{sec:method}
\textsc{RIPPLE} consists of two complementary components that jointly relax the rigid block-wise schedule of Semi-AR decoding, each targeting one of the limitations.
\emph{Within} the current decoding region, \textbf{Confidence-Adaptive Elastic Window (CAEW)} replaces fixed-size blocks with a dynamically expanding window and adaptively commits multiple tokens according to their confidence. This directly addresses the block-boundary delay (Observation~1): the active region grows continuously rather than in discrete block jumps, so stable tokens near a boundary no longer wait for a full block transition.
\emph{Beyond} the current decoding region, \textbf{Stability-Driven Ripple (SDR)} identifies early-stabilized seed tokens and expands decoding toward their neighboring positions in subsequent steps. This exploits the spatial propagation of stability (Observation~2): each stabilized token becomes a seed that pulls its neighborhood into the decoding frontier, allowing stable regions to propagate beyond the current window.

In short, CAEW governs \emph{how many} tokens are committed inside the active region, while SDR governs \emph{where} the active region should expand next. The two are complementary and operate within a single forward pass: at every step, the model predicts all masked positions once, and both components make their decisions from the same set of predictions.
An overview is provided in Fig.~\ref{fig:overview}.

\paragraph{Intra-window: Confidence-Adaptive Elastic Window (CAEW).}
Instead of decoding a fixed block of size $B$ before activating the next,
CAEW maintains a sliding window $\mathcal{W}_t=[\ell_t,r_t)$ whose two boundaries move independently\footnote{For clarity, we use $t$ to index decoding iterations in chronological order throughout this section.}.
The left boundary $\ell_t$ tracks the first still-masked position, while the right boundary $r_t$ slides right as tokens are committed:
\begin{equation*}
\ell_t=\min\{\,j: x_j^t=[\texttt{MASK}]\,\},
\qquad
r_t = c+B+U_t,
\end{equation*}
where $c$ is the fixed index of the first generated position (i.e., the start of the generation region, immediately after the prompt) and $U_t$ is the number of tokens committed so far.
As $U_t$ grows, $r_t$ slides rightward, so positions near the initial block boundary are gradually absorbed into the window instead of waiting for the next block, alleviating the block-boundary delay (Observation~1).

Within $\mathcal{W}_t$, CAEW commits multiple tokens per step according to their confidence.
Let $\mathcal{A}_t=\{\,j\in\mathcal{W}_t: x_j^t=[\texttt{MASK}],\, s_j^t\ge\tau_{\mathrm{conf}}\,\}$
be the set of high-confidence masked positions, and let $|\mathcal{A}_t|$ be its
cardinality. We commit the $k_t$ high-confidence positions in $\mathcal{A}_t$,
where the number of committed tokens is
\begin{equation*}
k_t =\max\!\bigl(k_{\min},\,\min(|\mathcal{A}_t|,\, k_{\max})\bigr).
\end{equation*}
Here $k_{\min}$ and $k_{\max}$ are integer hyperparameters: $k_{\min}$ guarantees decoding progress and $k_{\max}$ prevents over-aggressive parallel commitment. We denote the resulting intra-window commitments by $\mathcal{C}^{\mathrm{in}}_t$.

\paragraph{Out-of-window: Stability-Driven Ripple (SDR).}
Some out-of-window tokens stabilize on their own well before the window reaches them.
SDR detects these early-stabilized seed tokens, and then extends decoding to their neighboring positions in the following steps, letting stable regions propagate outward beyond the current window.
To detect stability, we track the temporal variation of each masked position with a decay-weighted KL divergence over the preceding $H$ steps,
\begin{equation*}
D_j^t=\sum_{\tau=1}^{H} w_\tau\,\mathrm{KL}\!\left(p_j^t \,\|\, p_j^{t-\tau}\right),
\qquad
w_\tau=\frac{e^{-\lambda\tau}}{\sum_{\tau'=1}^{H} e^{-\lambda\tau'}},
\end{equation*}

where $\lambda$ is a hyperparameter, it degrades the influence of the remote preceding steps. As we can see, a smaller $D_j^t$ indicates a more stable prediction, it showcases slight fluctuation in the preceding steps. It is worth noting that computing $D_j^t$ only reuses cached distributions and adds no extra decoding steps. A position outside the window is treated as a \emph{seed token} and committed speculatively if it is both confident and stable:
\begin{equation*}
\mathcal{S}_t=\{\,j\notin\mathcal{W}_t: x_j^t=[\texttt{MASK}],\ s_j^t\ge\tau_{\mathrm{conf}},\ D_j^t<\delta\,\}.
\end{equation*}
The joint confidence and stability requirement makes seed commitments far more conservative than ordinary confidence-based ones.

Motivated by the local propagation of stability (Observation~2), each seed then \emph{ripples} to its neighbors: the still-masked positions within radius $r$ of a seed are pulled into the window for the next step if their confidence passes a warming threshold $\tau_{\mathrm{ripple}}$ (with $\tau_{\mathrm{ripple}} < \tau_{\mathrm{conf}}$). This looser threshold only \emph{admits} a neighbor into the next window; the stricter $\tau_{\mathrm{conf}}$ still governs whether CAEW actually commits it.
\begin{equation*}
\mathcal{R}_t=\{\,j: \exists\, i\in\mathcal{S}_t,\ |j-i|\le r,\ x_j^t=[\texttt{MASK}],\ s_j^t\ge\tau_{\mathrm{ripple}}\,\}.
\end{equation*}
As we can see, positions in $\mathcal{S}_t$ can be deemed as the stable seed, which leads to $\mathcal{R}_t$.
$\mathcal{R}_t$ goes beyond the CAEW and find potential positions that would stabilize in subsequent steps.
These positions are injected into the next window, $\mathcal{W}_{t+1}\!\leftarrow\!\mathcal{W}_{t+1}\cup\mathcal{R}_t$, where CAEW decides whether to commit them in the next step.
Those that remain low-confidence simply expire. In this way, decoding expands not only as the window slides, but also outward around newly stabilized tokens.

The positions committed at step $t$ are thus
$\mathcal{C}_t=\mathcal{C}^{\mathrm{in}}_t\cup\mathcal{S}_t$,
i.e. the confident intra-window tokens together with the stable out-of-window seeds.
It is worth noting that the rippled neighbors $\mathcal{R}_t$ at this step are only scheduled, not committed.

\section{Experiments}
\label{sec:Experiments}

\subsection{Experimental Setup}

\paragraph{Models.}
We evaluate \textsc{RIPPLE} on two masked diffusion large language models of the same 8B scale but different training recipes: LLaDA-8B-Instruct~\cite{nie2025largelanguagediffusionmodels} and LLaDA-1.5~\cite{zhu2026llada}, where LLaDA-1.5 is a preference-aligned variant of LLaDA-8B obtained via reinforcement learning. Evaluating on both lets us verify that \textsc{RIPPLE} generalizes across models of the same size but different alignment.
Unless otherwise specified, we set the generation length to 256 and the block length to 32 for all methods; for \textsc{RIPPLE}, 32 denotes the initial window size $B$ rather than a fixed block. For the key hyperparameters of \textsc{RIPPLE}, we use a confidence threshold $\tau_{\mathrm{conf}}=0.9$, a ripple warming threshold $\tau_{\mathrm{ripple}}=0.6$, and a ripple radius $r=2$\footnote{Additional hyperparameter settings are provided in the supplementary material.}.


\paragraph{Datasets and Tasks.}
Our evaluation covers five benchmarks from three capability areas. For code
generation, we use HumanEval~\cite{chen2021evaluating} and
MBPP~\cite{austin2021program}. For general language understanding and factuality,
we use MMLU-Pro~\cite{wang2024mmlu} and
TruthfulQA~\cite{lin-etal-2022-truthfulqa}. For mathematical reasoning, we use
ASDiv~\cite{miao-etal-2020-diverse}.

\paragraph{Baselines.}
We compare \textsc{RIPPLE} against vanilla semi-autoregressive decoding and
recent training-free decoding acceleration methods, including
PC-sampler~\cite{huang2025pc}, Fast-dLLM~\cite{wu2025fast},
KLASS~\cite{kim2026klass}, Saber~\cite{dong2026saber}, and AHD~\cite{zou2026breaking}. All baselines
are evaluated under the same model and decoding settings for fair comparison.

\paragraph{Evaluation Metrics.}
For task performance, we use the standard metric of each benchmark.
For inference efficiency, we report the number of \emph{decoding steps}. We further report the \emph{speed-up}, defined as the ratio of the number of decoding steps of vanilla semi-autoregressive decoding to that of a given method under the same generation length. All experiments are conducted on 8$\times$NVIDIA H100 GPUs with a batch size of 1.

\subsection{Main Results}

\begin{table*}[t]
\centering
\small
\setlength{\tabcolsep}{4.2pt}
\renewcommand{\arraystretch}{1.12}
\resizebox{\textwidth}{!}{
\begin{tabular}{llccccccc}
\toprule
\textbf{Task} & \textbf{Metric} & \textbf{Vanilla} & \textbf{PC-sampler} & \textbf{Fast-dLLM} & \textbf{KLASS} & \textbf{Saber} & \textbf{AHD} & \cellcolor{blue!5}\textbf{Ours} \\
\midrule

\multirow{2}{*}{\textbf{HumanEval}}
& \textit{Score} $\uparrow$
& \baseval{42.68}
& 31.88 \negchg{(-10.80)}
& 43.29 \poschg{(+0.61)}
& 43.29 \poschg{(+0.61)}
& 42.07 \negchg{(-0.61)}
& \textbf{43.90} \poschg{(+1.22)}
& \cellcolor{blue!5} \textbf{43.90} \poschg{(+1.22)}\\
& \textit{Step} $\downarrow$
& \baseval{256}
& 256
& 75.88 \poschg{(-70\%)}
& 131.01 \poschg{(-49\%)}
& 82.07 \poschg{(-68\%)}
& 75.85 \poschg{(-70\%)}
& \cellcolor{blue!5} \textbf{71.31} \poschg{(-72\%)}\\
\midrule

\multirow{2}{*}{\textbf{MBPP}}
& \textit{Score} $\uparrow$
& \baseval{27.20}
& 25.60 \negchg{(-1.60)}
& 28.00 \poschg{(+0.80)}
& 27.20 \negchg{(0.00)}
& 25.40 \negchg{(-1.80)}
& 28.60 \poschg{(+1.40)}
& \cellcolor{blue!5} \textbf{28.80} \poschg{(+1.60)}\\
& \textit{Step} $\downarrow$
& \baseval{256}
& 256
& 73.01 \poschg{(-71\%)}
& 119.34 \poschg{(-53\%)}
& 77.70 \poschg{(-70\%)}
& 72.88 \poschg{(-72\%)}
& \cellcolor{blue!5} \textbf{70.45} \poschg{(-72\%)}\\
\midrule

\multirow{2}{*}{\textbf{MMLU-Pro}}
& \textit{Score} $\uparrow$
& \baseval{37.15}
& 35.01 \negchg{(-2.14)}
& 37.21 \poschg{(+0.06)}
& 37.26 \poschg{(+0.11)}
& 36.78 \negchg{(-0.37)}
& \textbf{38.48} \poschg{(+1.33)}
& \cellcolor{blue!5} 38.26 \poschg{(+1.11)} \\
& \textit{Step} $\downarrow$
& \baseval{256}
& 256
& 134.72 \poschg{(-47\%)}
& 188.14 \poschg{(-27\%)}
& \textbf{125.71} \poschg{(-51\%)}
& 133.02 \poschg{(-48\%)}
& \cellcolor{blue!5} 128.51 \poschg{(-50\%)}\\
\midrule

\multirow{2}{*}{\textbf{TruthfulQA}}
& \textit{Score} $\uparrow$
& \baseval{41.27}
& 41.78 \poschg{(+0.51)}
& 41.49 \poschg{(+0.22)}
& 41.37 \poschg{(+0.10)}
& 40.88 \negchg{(-0.39)}
& 41.98 \poschg{(+0.71)}
& \cellcolor{blue!5} \textbf{42.23} \poschg{(+0.96)}\\
& \textit{Step} $\downarrow$
& \baseval{256}
& 256
& 83.93 \poschg{(-67\%)}
& 104.26 \poschg{(-59\%)}
& 68.50 \poschg{(-73\%)}
& 72.21 \poschg{(-72\%)}
& \cellcolor{blue!5} \textbf{68.10} \poschg{(-73\%)}\\
\midrule

\multirow{2}{*}{\textbf{ASDiv}}
& \textit{Score} $\uparrow$
& \baseval{77.18}
& 74.97 \negchg{(-2.21)}
& 76.36 \negchg{(-0.82)}
& 76.79 \negchg{(-0.39)}
& 75.84 \negchg{(-1.34)}
& 78.79 \poschg{(+1.61)}
& \cellcolor{blue!5} \textbf{79.39} \poschg{(+2.21)}\\
& \textit{Step} $\downarrow$
& \baseval{256}
& 256
& 63.83 \poschg{(-75\%)}
& 114.52 \poschg{(-55\%)}
& 73.19 \poschg{(-71\%)}
& 60.21 \poschg{(-76\%)}
& \cellcolor{blue!5} \textbf{56.51} \poschg{(-78\%)} \\
\midrule

\multirow{2}{*}{\textbf{Average}}
& \textit{Score} $\uparrow$
& \baseval{45.10}
& 41.85 \negchg{(-3.25)}
& 45.27 \poschg{(+0.17)}
& 45.18 \poschg{(+0.09)}
& 44.19 \negchg{(-0.90)}
& 46.35 \poschg{(+1.25)}
& \cellcolor{blue!5} \textbf{46.52} \poschg{(+1.42)} \\
& \textit{Step} $\downarrow$
& \baseval{256}
& 256
& 86.27 \poschg{(-66\%)}
& 131.45 \poschg{(-49\%)}
& 85.43 \poschg{(-67\%)}
& 82.83 \poschg{(-68\%)}
& \cellcolor{blue!5} \textbf{78.98} \poschg{(-69\%)} \\

\bottomrule
\end{tabular}
}
\caption{Evaluation results of LLaDA-1.5 on five benchmarks. }
\label{tab:main_results_llada15}
\end{table*}


Tables~\ref{tab:main_results_llada8b} and~\ref{tab:main_results_llada15} report the main results on LLaDA-8B-Instruct and LLaDA-1.5 across five benchmarks. We compare \textsc{RIPPLE} with vanilla decoding and five representative decoding baselines (PC-sampler, Fast-dLLM, KLASS, Saber, and AHD). Overall, \textsc{RIPPLE} achieves the best accuracy--efficiency trade-off across both models. On LLaDA-8B-Instruct, \textsc{RIPPLE} improves the average score over vanilla decoding from 44.32 to 47.61 while reducing the average decoding steps from 256 to 74.41, corresponding to a 71\% reduction in decoding steps. On LLaDA-1.5, \textsc{RIPPLE} similarly improves the average score from 45.10 to 46.52 and reduces the average decoding steps from 256 to 78.98, yielding a 69\% step reduction. Compared with the strongest baseline, AHD, \textsc{RIPPLE} achieves higher average accuracy with fewer decoding steps, confirming that its advantage comes not merely from acceleration but from a better overall trade-off. These results show that \textsc{RIPPLE} does not trade accuracy for speed.

\begin{figure*}[t]
  \centering
  \begin{subfigure}[t]{0.33\textwidth}
    \centering
    \includegraphics[width=\linewidth]{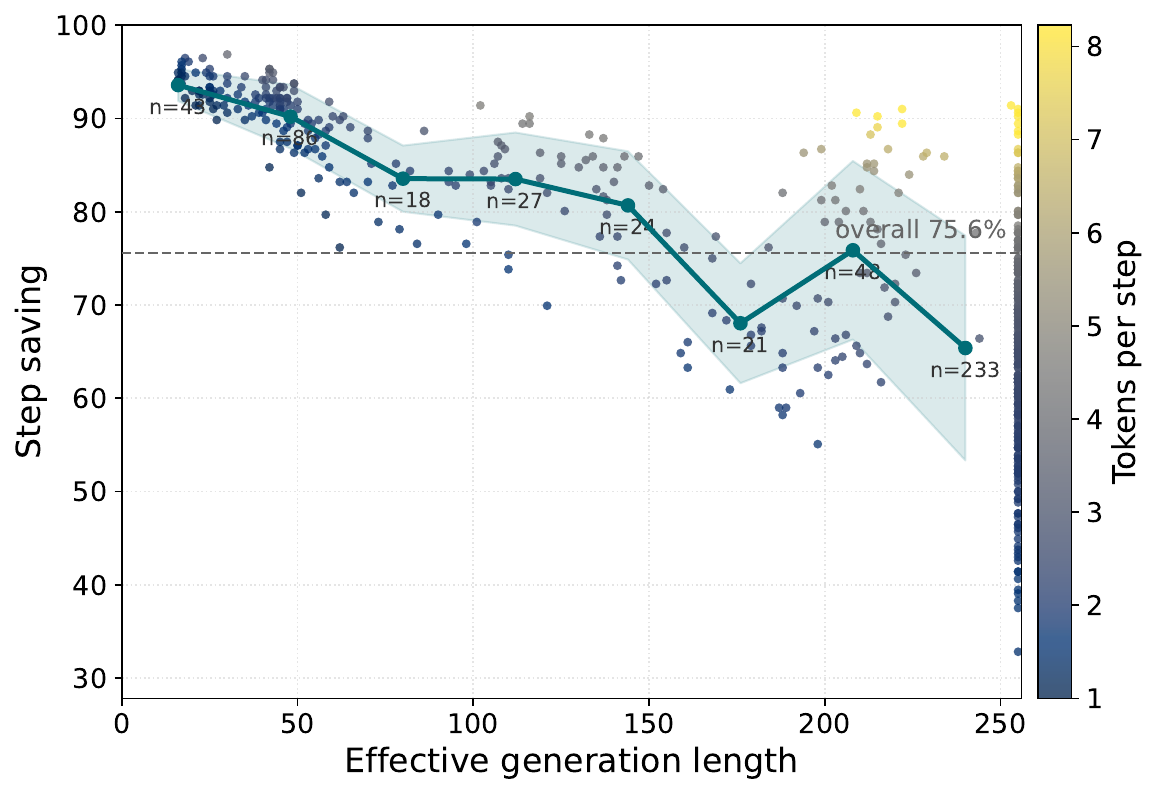}
    \caption{MBPP}
    \label{fig:gain-mbpp}
  \end{subfigure}
  \hfill
  \begin{subfigure}[t]{0.33\textwidth}
    \centering
    \includegraphics[width=\linewidth]{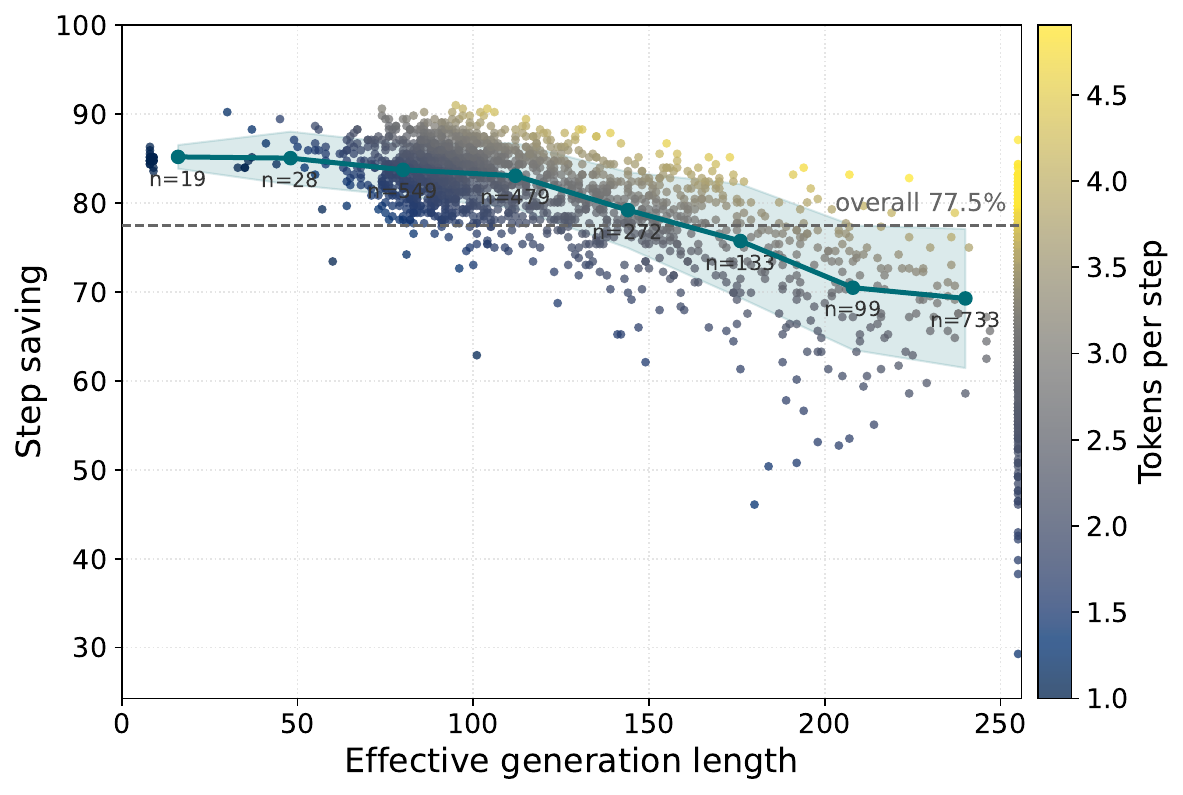}
    \caption{ASDiv}
    \label{fig:gain-asdiv}
  \end{subfigure}
  \hfill
  \begin{subfigure}[t]{0.33\textwidth}
    \centering
    \includegraphics[width=\linewidth]{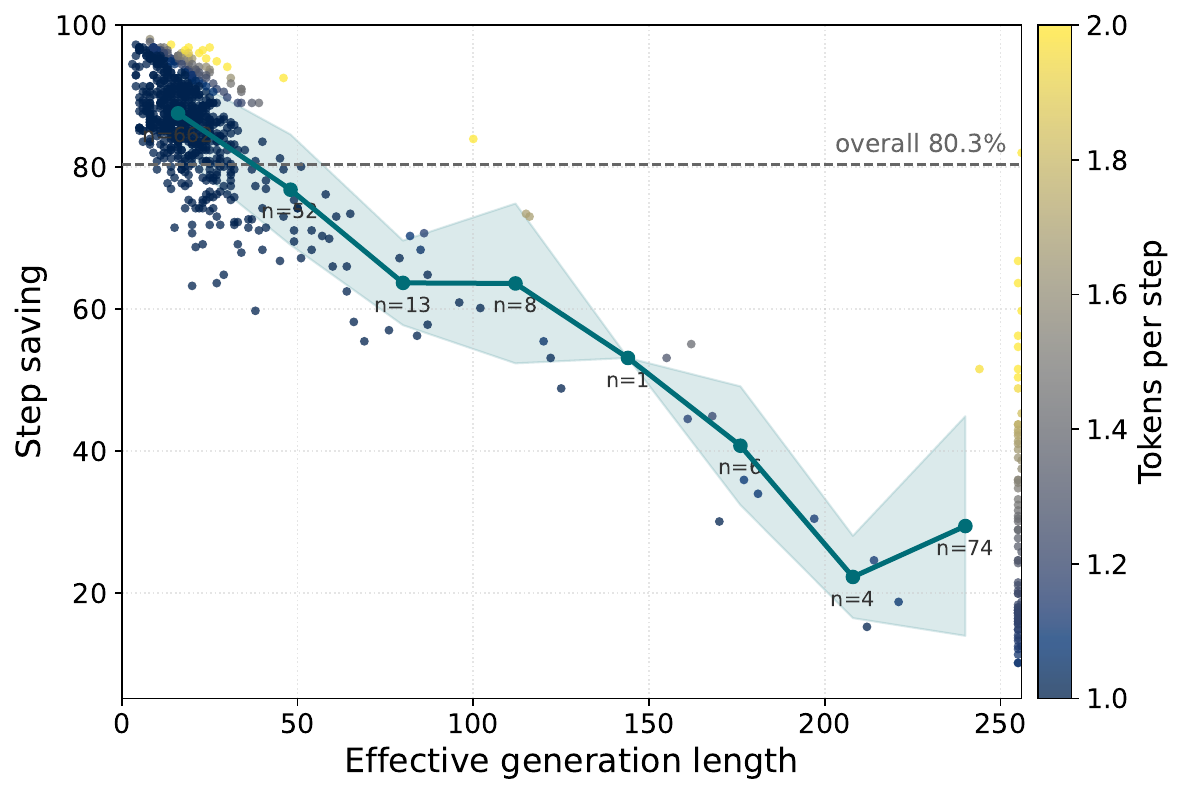}
    \caption{TruthfulQA}
    \label{fig:gain-truthfulqa}
  \end{subfigure}
  \caption{%
    Per-sample decoding-step savings of \textsc{RIPPLE} across three tasks.
}
  \label{fig:gain}
\end{figure*}

\paragraph{Per-sample efficiency analysis.}

Figure~\ref{fig:gain} reports the per-sample decoding efficiency of
\textsc{RIPPLE} on three tasks spanning code generation (MBPP),
mathematical reasoning (ASDiv), and truthfulness evaluation (TruthfulQA).
Instead of a single aggregate speed-up, we plot the step saving of
\emph{every} generated sample against its effective generation length, which
lets us characterize \emph{where} the savings arise. In each panel, a point is
a single sample: its $x$-coordinate is the effective generation length (tokens
before \texttt{<eos>}), its $y$-coordinate is the fraction of decoding steps
saved relative to the vanilla Semi-AR baseline ($256$ steps, one
token per step; $1-\mathrm{steps}/256$), and its color encodes per-sample
parallelism (tokens decoded per step, $\mathrm{len}/\mathrm{steps}$). The teal
curve is the mean saving over $32$-token length bins with a $\pm1$
standard-deviation band, and the dashed line marks the overall mean saving.
Across the three tasks \textsc{RIPPLE} reduces the decoding cost by
$4.1$--$5.1\times$ on average (removing $75.6\%$, $77.5\%$, and $80.3\%$ of the
baseline steps, respectively), and it does so without sacrificing quality:
\textsc{RIPPLE} attains accuracy of
$34.60$ on MBPP, $79.91$ on ASDiv, and $42.84$ on TruthfulQA, consistent
with the main results in Table~\ref{tab:main_results_llada8b}.

The per-length trend reveals that the saving is driven by two complementary
factors: shorter generations and higher decoding parallelism. Short samples
benefit most: outputs shorter than $64$ tokens save $85$--$91\%$ of the steps
across all three tasks, since fewer positions need to be committed. Crucially,
the gain is not merely early stopping on short inputs: on MBPP and ASDiv, whose
outputs span the full length range, near-maximal-length samples still save more
than $65\%$ of the steps. At a fixed length, the vertical spread reflects
per-sample parallelism (point color): on MBPP, higher tokens-per-step ratios yield larger reductions, showing that \textsc{RIPPLE} adaptively exploits positions that can
be confidently committed in parallel. These two factors also explain the
task-dependent trends: TruthfulQA attains the highest overall saving
($80.3\%$) mainly because its generations are typically short in our evaluation
setting, even though its parallelism is the lowest of the three tasks, whereas
MBPP and ASDiv sustain high savings on much longer outputs through parallel
commitment.

\subsection{Case Study}

\begin{figure*}[t]
  \centering
  \includegraphics[width=\textwidth]{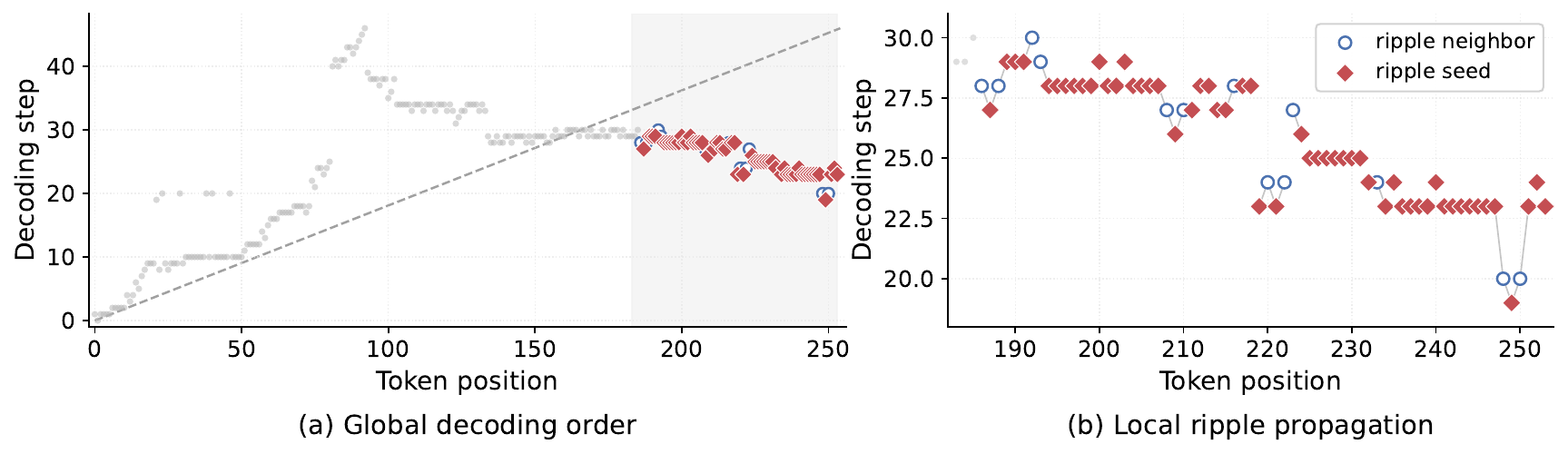}
  \caption{%
    \textbf{Decoding trace of \textsc{RIPPLE} on the MBPP example
    \texttt{sort\_mixed\_list}} (global order and a magnified local region).
    Each point is a token at its sequence position ($x$) and first-commit step
    ($y$). Gray: tokens committed in parallel by CAEW; diamonds: out-of-window
    stability seeds; circles: their rippled neighbors.
    }
  \label{fig:casestudy}
\end{figure*}

Figure~\ref{fig:casestudy} illustrates the stability-driven decoding
behavior of \textsc{RIPPLE} on the MBPP problem
\textit{\textbf{sort\_mixed\_list}}. The example is generated by
LLaDA-8B-Instruct, and
the resulting program passes all unit tests. In
Figure~\ref{fig:casestudy}(a), the
dashed line provides a normalized left-to-right reference, and the shaded
region is enlarged in Figure~\ref{fig:casestudy}(b). 
The trace first demonstrates the confidence-based parallelism within the
active window. Rather than committing one token per iteration, \textsc{RIPPLE}
commits multiple confident tokens simultaneously, producing the horizontal bands visible in Figure~\ref{fig:casestudy}(a). In this example, it generates a 254-token answer using only 47 decoding steps, corresponding to 5.4 committed tokens per step on average and up to 35 tokens in a single step. Beyond this in-window parallelism, the decoding order is not constrained by fixed block boundaries. Many positions near the end of the sequence, approximately positions $183$--$253$, are committed substantially earlier than suggested by the normalized left-to-right reference. These early commitments act as \emph{stability seeds}: once an out-of-window token satisfies both the stability criteria, \textsc{RIPPLE} commits it and expands the next-step candidate window toward its local neighborhood. As shown in
Figure~\ref{fig:casestudy}(b), neighboring positions are consequently
considered earlier than under a purely position-driven schedule. This
locally structured progression is consistent with our observation that
token stability propagates spatially along the sequence.
Overall, this example shows how \textsc{RIPPLE} combines confidence-based batch commitment within the active window with stability propagation beyond the current window. Instead of waiting for a fixed decoding frontier to reach every position, it uses early-stabilized tokens as seeds to proactively schedule their neighboring positions. The generated program remains functionally correct, demonstrating that substantial step reduction can be achieved without sacrificing correctness in this example.

\subsection{Ablation Study}

\begin{table}[t]
\centering
\small
\begin{tabular}{llcc}
  \toprule
  Dataset & Variant & Score $\uparrow$ & Steps $\downarrow$ \\
  \midrule
  MBPP
    & \textsc{RIPPLE} (full)       & \textbf{34.60} & \textbf{62.55} \\
    & w/o CAEW batching   & 34.20          & 174.97 \\
    & w/o SDR     & 31.60          & 75.26 \\
  \midrule
  TruthfulQA
    & \textsc{RIPPLE} (full)       & \textbf{42.84} & \textbf{50.39} \\
    & w/o CAEW batching   & \textbf{42.84} & 130.99 \\
    & w/o SDR     & 41.86          & 100.00 \\
  \bottomrule
\end{tabular}
\caption{%
Ablation of the intra-window CAEW and out-of-window SDR. }
\label{tab:ablation}
\end{table}

We divide \textsc{RIPPLE} into two components according to whether they operate inside or outside the active window. The intra-window component, CAEW, adaptively commits multiple confident tokens per step, whereas the out-of-window component, SDR, detects stable tokens beyond the current window and propagates decoding toward their neighborhoods. To ablate CAEW batching, we retain the full SDR mechanism but restrict the active window to commit only one token per step ($k{=}1$). Conversely, the second variant (w/o SDR) retains CAEW batching but
removes both out-of-window stable-token commitment and its neighborhood
propagation.

As shown in Table~\ref{tab:ablation}, restricting CAEW to a single in-window token barely changes accuracy ($34.60\!\rightarrow\!34.20$ on MBPP, $42.84\!\rightarrow\!42.84$ on TruthfulQA) but substantially increases the required steps, from $62.55$ to $174.97$ on MBPP and from $50.39$ to $130.99$ on TruthfulQA. This confirms that confidence-based batch commitment is the main source of decoding efficiency, and that committing multiple tokens per step does not degrade accuracy relative to the conservative $k{=}1$ decoding. Removing SDR degrades \emph{both} accuracy and efficiency. Accuracy drops from $34.60$ to $31.60$ on MBPP and from $42.84$ to $41.86$ on TruthfulQA, while the step count \emph{increases} from $62.55$ to $75.26$ and from $50.39$ to $100.00$, respectively. By committing already-stable out-of-window tokens early, SDR removes steps that would otherwise be spent waiting for the window to reach those positions. Thus SDR is not merely an efficiency add-on---it both accelerates decoding and improves final quality. This directly confirms the value of the ripple pattern quantified in Observation~2 (95.7\% spatial clustering, 79.9\% temporal propagation): SDR turns that latent structure into concrete gains in both speed and accuracy.

Together, these results show that the two components are complementary: CAEW provides efficient parallel commitment within the active window, while SDR extends this efficiency beyond the active window and, by resolving stable positions early, additionally improves accuracy.


\section{Conclusion}
\label{sec:conclusion}
We presented \textsc{RIPPLE}, a training-free decoding algorithm built on a simple observation: in dLLMs, many tokens settle into their final prediction long before a block-wise schedule permits them to be committed, and such stabilization does not occur in isolation---it ripples to neighboring positions. \textsc{RIPPLE} turns this into a decoding rule, pairing confidence-based batch commitment inside the active window with stability-driven expansion around early-stabilized tokens beyond it, so that decoding follows where the sequence is actually converging rather than a fixed left-to-right frontier. 

Across five benchmarks, this consistently cuts decoding steps while preserving or improving accuracy. The broader takeaway is a shift in how stability is used: not as a per-token verdict on whether a prediction is ready, but as a signal for \emph{where decoding should go next}. We hope this reframing---stability as a scheduling signal, not merely a convergence check---informs future parallel decoders for diffusion language models.

\bibliography{aaai2027}


\end{document}